\documentclass[letterpaper]{article} 
\usepackage{aaai2027}  
\usepackage[hyphens]{url}  
\usepackage{graphicx} 
\usepackage{natbib}  
\usepackage{caption} 
\usepackage{algorithm}
\usepackage{algorithmic}
\usepackage{booktabs}
\usepackage{amsmath}
\usepackage{amssymb}
\usepackage{tcolorbox}
\usepackage{colortbl}
\usepackage{float}
\usepackage{dblfloatfix}
\definecolor{bestblue}{RGB}{31,78,152}
\definecolor{nextblue}{RGB}{104,148,216}
\definecolor{cocopink}{RGB}{249,217,216}
\definecolor{cocolav}{RGB}{218,215,238}
\newcommand{\donecell}{\cellcolor{green!8}$\checkmark$ completed}

\newcommand{\plancell}{\cellcolor{red!7}planned}
\newcounter{proposition}
\newtcolorbox{propositionbox}{colback=black!6, colframe=black,
  boxrule=0.5pt, arc=2mm, left=5pt, right=5pt, top=4pt, bottom=4pt,
  boxsep=0pt, before skip=8pt, after skip=8pt}
\newcounter{remark}
\newtcolorbox{remarkbox}{colback=red!4, colframe=red!35!white,
  boxrule=0.6pt, arc=2mm, left=5pt, right=5pt, top=4pt, bottom=4pt,
  boxsep=0pt, before skip=8pt, after skip=8pt}
\newcommand{\rembox}[2]{\begin{remarkbox}%
\refstepcounter{remark}\label{#1}\textbf{Remark~\theremark.}\ \itshape #2%
\end{remarkbox}}
\newcommand{\propbox}[3]{\begin{propositionbox}%
\refstepcounter{proposition}\label{#1}\textbf{Proposition~\theproposition}
\textbf{(#2).}\ \itshape #3%
\end{propositionbox}}
\title{Opposites Attract: Deep Graph Anticlustering for Fair Student Group Formation}
\author{
    Elif Hucumenoglu\textsuperscript{\rm 1},
    Ching-En Chiu\textsuperscript{\rm 1},
    Emma Rainbow\textsuperscript{\rm 1},
    Zohaib Akhtar\textsuperscript{\rm 1},
    Imad Jaimoukha\textsuperscript{\rm 1},
    Danimir Mandic\textsuperscript{\rm 2},
    Danilo P. Mandic\textsuperscript{\rm 1}
}
\affiliations{
    \textsuperscript{\rm 1}Imperial College London\\
    \textsuperscript{\rm 2}University of Belgrade\\
    elif.hucumenoglu14@imperial.ac.uk,
    ching-en.chiu18@imperial.ac.uk,
    e.rainbow@imperial.ac.uk,\\
    z.akhtar@imperial.ac.uk,
    i.jaimouka@imperial.ac.uk,
    danimir.mandic@uf.bg.ac.rs,\\
    d.mandic@imperial.ac.uk
}

\begin{document}

\maketitle

\begin{abstract}
Collaborative group work is central to university education,
and evidence favours groups that mix skill levels,
where students learn by explaining and by encountering alternative
perspectives.
Forming such groups, from tutorials to project teams, creates a recurring
allocation challenge, as each cohort should be partitioned into groups
that are internally diverse, comparable to one another in strength, and
demographically fair.
Satisfying all three requirements simultaneously is a combinatorially
hard optimisation problem, beyond what manual allocation can
reliably deliver.
To address this challenge, we present \emph{deep graph anticlustering}, the
joint learning paradigm of a student skill representation and a diverse, fair
partition. This is achieved through a graph attention encoder,
trained with a joint-embedding
objective, and a differentiable group assignment, optimised
together under a prescribed diversity level, group size bounds, and
fairness constraints, and integrated directly into the deployed pipeline. Evaluation of the proposed grouping on two undergraduate
cohorts at Imperial College
London shows that the learned groups are more skill-diverse than the
manual allocations and reduce
demographic imbalance relative to the operational manual allocations by
$64\%$ and $76\%$ in the two retrospective cohorts. The Department of Electrical and Electronic Engineering has adopted
the framework to form the 2026/27 tutorial groups, with learning outcomes to be assessed at the end of the year.
\end{abstract}

\section{Introduction}

Universities routinely allocate students to tutorial and project groups,
and the composition of these groups conditions the quality of
collaborative learning~\citep{slavin1980cooperative,
johnson2009educational}. An effective student group allocation satisfies
three requirements simultaneously: (i) each group should contain a mix of
skill levels; (ii) the groups should be comparable to one another in
overall strength; and (iii) attributes such as gender, special needs, and
home/overseas status
should be catered for. Identifying such an allocation remains
challenging because student skills are latent, unlabelled, and inherently
relational, emerging from the comparison of exam mark profiles rather than
from absolute attainment alone. Yet, current practice typically
relies on manual group allocation, while balancing all three requirements
simultaneously exceeds what a manual process can reliably deliver.

A graph-theoretic method for fair and skill-diverse group formation
was recently introduced by Jenkins \textit{et al.}~\citeyearpar{jenkins2026fair}
in the Department of Electrical and Electronic
Engineering at Imperial College London, designed for both the Electrical
and Electronic Engineering (EEE) and Electronic and Information
Engineering (EIE) cohorts. The
method represents students as vertices of a correlation graph, embeds
them onto a skill space through a Laplacian eigenmap, and allocates
groups with a variable neighborhood search under fairness and size
constraints. However, two limitations still remain.
\textbf{\textit{First}, the notion of vertex similarity is fixed in advance
by a hand-designed kernel rather than learned from data.} The kernel
prescribes a single notion of similarity for every cohort, and the
eigenmap is a deterministic function of this kernel. The
representation is therefore determined by the kernel and is not learned jointly with the grouping
objective. \textbf{\textit{Second}, within-group diversity is maximised rather
than prescribed, yet the appropriate level of mixing is a
pedagogical choice that varies across departments.} Strong mixing of student skills supports peer
explanation, whereas groups whose members have more similar attainment allow a tutor to pace a
session more evenly. The preferred balance between the two differs
across departments. Consequently, a method that can only maximise
diversity offers no means of prescribing this level.

To address these limitations, we present \emph{deep graph
anticlustering},
the joint learning of a skill representation and a diverse, fair,
and balanced student group formation under a prescribed diversity
level. Anticlustering, the partitioning of a set into groups
that are internally diverse and mutually similar, has so far been
studied with fixed features and combinatorial
heuristics~\citep{papenberg2024kplus}, whereas deep clustering has
pursued the opposite objective of compact
groups~\citep{xie2016unsupervised}. Appendix~D illustrates this
reversal of the clustering objective on a synthetic population. We hypothesise that learning the
skill representation jointly with the partition mechanism improves
demographic balance while providing explicit control of diversity,
relative to both manual allocation and a fixed spectral embedding. To the best of
our knowledge, this is the first anticlustering framework that learns
the representation jointly with the partition and prescribes, rather
than maximises, the within-group diversity. Our
contributions are threefold:
\begin{itemize}
\item We present the \emph{deep graph anticlustering} framework, which
learns the student skill representation and the anticlustering partition jointly
under a prescribed diversity level.
\item We evaluate the framework on real cohorts from two degree
programmes (EEE and EIE) against the allocations in current use, and
show that the learned groups are both more diverse and more demographically
balanced than the manual ones.
\item We report the deployment of the framework, which the department
has adopted to form the EEE and EIE tutorial groups of
the 2026/27 academic year.
\end{itemize}

\section{Related Work}

The anticlustering paradigm reverses the objective of cluster analysis and was
formalised by Sp{\"a}th~\citeyearpar{spath1986anticlustering} as the
maximisation of the within-group variance criterion. Subsequent approaches have typically
employed exchange heuristics, which iteratively swap elements between
groups, with Papenberg and
Klau~\citeyearpar{papenberg2021using} optimising k-means and diversity
criteria under equal group sizes and
Papenberg~\citeyearpar{papenberg2024kplus} extending the criterion to
higher distributional moments. Despite their effectiveness, existing
anticlustering methods operate on features that are fixed before the
search begins, and the partition therefore inherits the
limitations of the given representation.

In contrast, deep clustering learns the representation and the cluster
assignments jointly.
Xie \textit{et al.}~\citeyearpar{xie2016unsupervised} minimise the
divergence between the soft cluster assignments and a sharpened
target distribution, drawing each sample toward the centroid of the
assigned cluster, yielding compact, well-separated clusters, a
behaviour shared by deep fair clustering
methods~\citep{li2020deep}. However, existing deep clustering
methods exhibit the reverse of the behaviour that the proposed
framework requires. Fairness-constrained partitioning
was introduced by Chierichetti
\textit{et al.}~\citeyearpar{chierichetti2017fair}. In our approach, we
adopt the balance notion of Chierichetti
\textit{et al.}~\citeyearpar{chierichetti2017fair} as a differentiable
penalty in the proposed objective.

The components of the proposed framework draw upon graph attention
encoders~\citep{velickovic2018graph}, unsupervised graph
representation learning~\citep{kipf2016variational}, and the
joint-embedding objective of VICReg~\citep{bardes2022vicreg}, which
Van Assel \textit{et al.}~\citeyearpar{vanassel2025joint} show to
outperform reconstruction-based objectives when nuisance factors are
large. The immediate predecessor is the approach of Jenkins
\textit{et al.}~\citeyearpar{jenkins2026fair}, previously deployed in the
EEE department, which combines a fixed
spectral embedding with a variable neighbourhood search, whereas our
framework employs a single differentiable objective while
retaining its graph construction and constraint set.

\section{Methodology}
\begin{figure*}[t]
\centering
\includegraphics[width=0.96\textwidth]{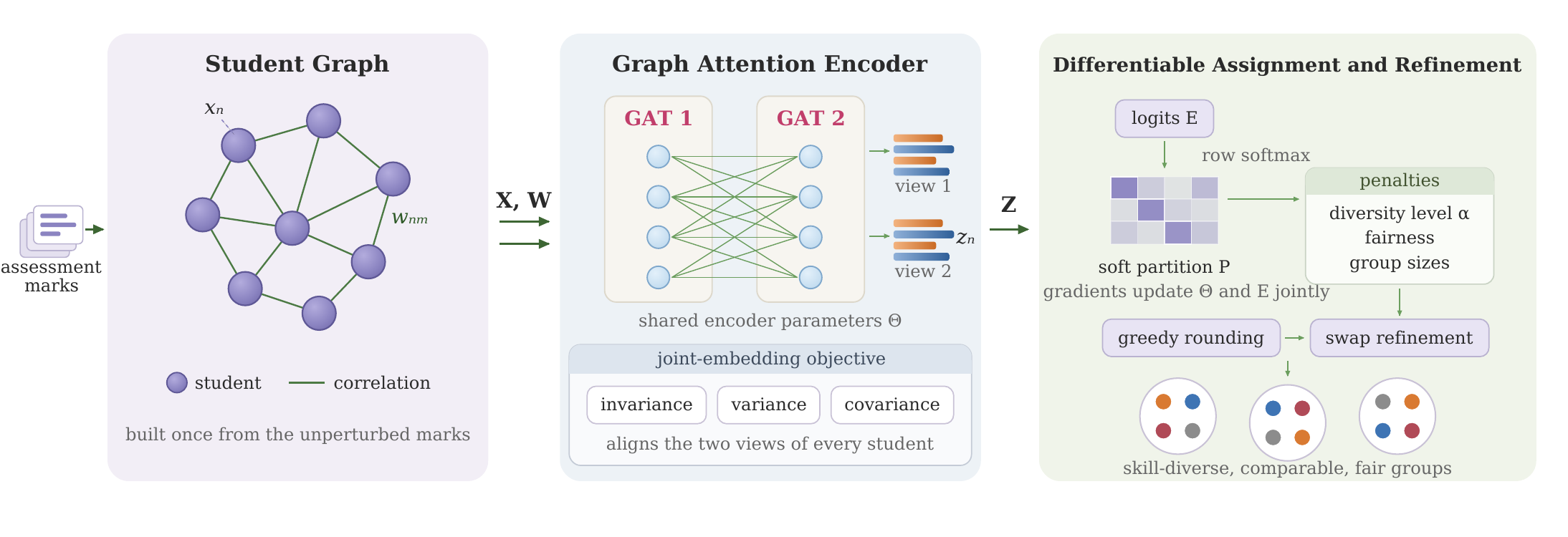}
\caption{Overview of deep graph anticlustering. Left: The student
graph is constructed once from the unperturbed assessment marks.
Middle: Two perturbed views are encoded by a shared graph attention
encoder, trained with the joint-embedding objective. Right: The soft
partition, optimised jointly with the encoder under the diversity,
fairness, and size penalties, is discretised and refined into the
final groups.}
\label{fig:teaser}
\end{figure*}

Deep graph anticlustering partitions a student cohort into $k$ groups of
near-equal size that are skill-diverse within each group, comparable
across groups, and fair with respect to sensitive student attributes, as
illustrated in Figure~\ref{fig:teaser}.

\subsubsection{Notation.}
Let $\mathbf{X} \in \mathbb{R}^{N \times L}$ denote the marks of a cohort
of $N$ students across $L$ assessment components, and let
$\mathbf{S} \in \{0,1\}^{N \times A}$ collect the binary sensitive
student attributes, with $A$ as the number of attributes. The row
$\mathbf{x}_n$ of $\mathbf{X}$ represents the mark profile of student
$n$, and each column is standardised to zero mean and unit variance
across the cohort. The cohort is represented as a weighted student
graph with adjacency
\begin{equation}
W_{nm} =
\begin{cases}
\exp\!\big(\mathrm{Corr}^2(\mathbf{x}_n,\mathbf{x}_m)/\delta\big),
& \mathrm{Corr}(\mathbf{x}_n,\mathbf{x}_m) \ge c,\\
0, & \text{otherwise},
\end{cases}
\label{eq:graph}
\end{equation}
where $\mathrm{Corr}(\cdot,\cdot)$ denotes the Pearson correlation
between mark profiles, $c$ the correlation threshold, and $\delta$ the
kernel bandwidth. The set
$\mathcal{N}(n) = \{\, m : W_{nm} > 0 \,\} \cup \{n\}$ denotes the
neighbourhood of student $n$.

\subsubsection{Joint-embedding skill representation.}
The skill representation is learned using a joint-embedding
objective~\citep{bardes2022vicreg}, which trains an encoder of two
graph attention layers~\citep{velickovic2018graph} on the exam mark
profiles. The representation should be invariant to the absolute
level of a profile, as skill emerges from the comparison of profiles rather than
from absolute attainment. We therefore generate two views of each
student,
\begin{equation}
\tilde{\mathbf{x}}_n = s_n \mathbf{x}_n + a_n \mathbf{1} +
\boldsymbol{\varepsilon}_n,
\label{eq:views}
\end{equation}
where $s_n \sim \mathrm{LogNormal}(0,\sigma_s^2)$ is a multiplicative
rescaling factor, $a_n \sim \mathcal{N}(0,\sigma_a^2)$ an additive
shift, and
$\boldsymbol{\varepsilon}_n \sim \mathcal{N}(\mathbf{0},
\sigma_{\varepsilon}^2 \mathbf{I})$ an additive noise term. The level
and scale perturbations alter a profile while preserving the shape of
the profile, and the noise term provides further augmentation. The
joint-embedding objective therefore encourages a representation that is
insensitive to these changes and captures relative skill profiles
rather than overall attainment. Both views are encoded on the student
graph, constructed once from the unperturbed marks. The following
proposition shows that the perturbations leave this graph unchanged
up to the noise term.
\propbox{prop:invariance}{Invariance of the correlation graph}{For
any $s > 0$ and $a \in \mathbb{R}$,
\[
\mathrm{Corr}(s\,\mathbf{x}_n + a\mathbf{1}, \mathbf{x}_m) =
\mathrm{Corr}(\mathbf{x}_n, \mathbf{x}_m).
\]
Consequently, the graph of Equation~\ref{eq:graph} is invariant to the
level and scale perturbations of Equation~\ref{eq:views}, up to the
noise term $\boldsymbol{\varepsilon}_n$.}
\noindent The proof is provided in Appendix~A.

Each layer of the graph encoder first transforms its input through a
learnable weight matrix, which yields the intermediate features,
$\mathbf{g}_n = \mathbf{T}^{(1)}\tilde{\mathbf{x}}_n$, in the first
layer, and $\mathbf{g}'_n = \mathbf{T}^{(2)}\mathbf{h}_n$ in the
second, where $\mathbf{h}_n$ denotes the output of the first layer,
defined in Equation~\ref{eq:encoder}. These
intermediate features determine the attention coefficients,
$\alpha_{nm}$, in the first layer, and $\alpha'_{nm}$ in
the second, defined as
\begin{equation}
\begin{gathered}
e_{nm} = \mathrm{LeakyReLU}\big(\mathbf{u}^{\top}\mathbf{g}_n
+ \mathbf{v}^{\top}\mathbf{g}_m\big), \\
\alpha_{nm} =
\frac{\exp(e_{nm})}{\sum_{m' \in \mathcal{N}(n)} \exp(e_{nm'})},
\end{gathered}
\label{eq:att}
\end{equation}
where $\mathbf{u}$ and $\mathbf{v}$ are the learnable attention
vectors of the layer, and $\alpha'_{nm}$ is obtained analogously
from $\mathbf{g}'_n$. Subsequently, each layer aggregates its
intermediate features with the corresponding attention
coefficients, which yields the layer outputs
\begin{equation}
\begin{gathered}
\mathbf{h}_n = \mathrm{ReLU}\!\Big(\sum_{m \in \mathcal{N}(n)}
\alpha_{nm}\, \mathbf{g}_m\Big), \\
\mathbf{z}_n = \sum_{m \in \mathcal{N}(n)}
\alpha'_{nm}\, \mathbf{g}'_m,
\end{gathered}
\label{eq:encoder}
\end{equation}
where $\mathbf{z}_n \in \mathbb{R}^{d}$ represents the
$d$-dimensional skill embedding of student $n$ and
$\mathbf{z}^{(v)}_n$ the embedding of the $v$-th view, with
$v \in \{1,2\}$. The
parameters $\Theta = \{\mathbf{T}^{(i)}, \mathbf{u}^{(i)},
\mathbf{v}^{(i)}\}_{i=1}^{2}$ collect the weight matrices and
attention vectors of the two layers, with the superscript $i$
indexing the layer.

The first component of the training objective is the
joint-embedding loss
\begin{multline}
L_{\mathrm{JE}} =
\frac{\lambda_{\mathrm{inv}}}{Nd} \sum_{n=1}^{N}
\big\lVert \mathbf{z}^{(1)}_n - \mathbf{z}^{(2)}_n \big\rVert^2 \\
+ \sum_{v \in \{1,2\}}
\Big( \lambda_{\mathrm{var}}\, \Omega^{(v)}_{\mathrm{var}}
+ \lambda_{\mathrm{cov}}\, \Omega^{(v)}_{\mathrm{cov}} \Big),
\label{eq:je}
\end{multline}
where $\lVert\mathbf{z}^{(1)}_n - \mathbf{z}^{(2)}_n\rVert^{2}$
denotes the invariance term, $\Omega^{(v)}_{\mathrm{var}}$ the
variance regulariser, and $\Omega^{(v)}_{\mathrm{cov}}$ the
covariance regulariser of the $v$-th view, with the $\lambda$
factors weighting the terms. The
regularisers are defined as
\begin{equation}
\begin{aligned}
\Omega^{(v)}_{\mathrm{var}} &= \frac{1}{d} \sum_{j=1}^{d}
\max\!\big(0,\, 1 - \sigma^{(v)}_j\big), \\
\Omega^{(v)}_{\mathrm{cov}} &= \frac{1}{d^2} \sum_{i \ne j}
\big[\mathbf{C}^{(v)}\big]_{ij}^{2},
\end{aligned}
\label{eq:vicreg-reg}
\end{equation}
where $\sigma^{(v)}_j$ denotes the standard deviation of the $j$-th
embedding dimension and $\mathbf{C}^{(v)}$ the covariance matrix of
the centred embeddings. The regulariser
$\Omega^{(v)}_{\mathrm{var}}$ maintains the spread of every embedding
dimension above a unit threshold and thereby prevents the collapse of
the cohort onto a single point, whereas $\Omega^{(v)}_{\mathrm{cov}}$
decorrelates the embedding dimensions such that each dimension captures
a distinct direction of skill.

The loss is averaged over $V$
independently drawn pairs of views. The embeddings of the unperturbed
marks, $\mathbf{z}_n$, enter the grouping statistics during training
and form the final embeddings after training.

\subsubsection{Differentiable group assignment.}
A hard partition, which places each student in exactly one group, is
a discrete object and offers no gradients to learn from. Most
existing anticlustering methods therefore resort to combinatorial
search, such as pairwise exchanges of students, which improves the
partition one exchange at a time but is prone to spurious local optima. We
instead make the assignment differentiable, such that the partition
can be optimised by gradient descent, jointly with the
representation. To
this end, the assignment is parametrised by the logit matrix
$\mathbf{E} \in \mathbb{R}^{N \times k}$, whose $(n,g)$-th entry,
$E_{ng}$, is the logit of student $n$ belonging to group $g$. The row-wise softmax of
$\mathbf{E}$ yields the assignment matrix
$\mathbf{P} \in [0,1]^{N \times k}$, whose $(n,g)$-th entry,
$P_{ng} = \exp(E_{ng}) / \sum_{h=1}^{k} \exp(E_{nh})$, represents the
probability that student $n$ belongs to group $g$. Every group-level quantity of the objective is
computed from these probabilities, with the soft group statistics
defined as
\begin{equation}
\begin{gathered}
n_g = \sum_{n} P_{ng},
\qquad
\boldsymbol{\mu}_g = \frac{1}{n_g} \sum_{n} P_{ng}\, \mathbf{z}_n, \\
\pi_{ga} = \frac{1}{n_g} \sum_{n} P_{ng}\, S_{na},
\qquad
\bar{\pi}_a = \frac{1}{N} \sum_{n} S_{na},
\end{gathered}
\label{eq:soft-stats}
\end{equation}
where $n_g$ denotes the soft size of group $g$,
$\boldsymbol{\mu}_g$ the centroid of the skill embeddings of
group $g$, $\pi_{ga}$ the proportion of attribute $a$ within group $g$,
and $\bar{\pi}_a$ the same proportion over the whole cohort.

The diversity of a grouping is quantified in the skill space through
variances. The soft group statistics provided in
Equation~\ref{eq:soft-stats} yield the within-group variance, $V_w$,
and the total variance, $V_t$, defined as
\begin{equation}
V_w = \frac{1}{N} \sum_{n,g} P_{ng}
\big\lVert \mathbf{z}_n - \boldsymbol{\mu}_g \big\rVert^2,
\qquad
V_t = \frac{1}{N} \sum_{n}
\big\lVert \mathbf{z}_n - \bar{\mathbf{z}} \big\rVert^2,
\label{eq:variances}
\end{equation}
where $\bar{\mathbf{z}}$ is the cohort centroid.

The joint-embedding loss and the penalties on these statistics form
the full objective, $L$, which is minimised jointly over $\Theta$ and
$\mathbf{E}$ and defined as
\begin{multline}
L = L_{\mathrm{JE}}
+ \lambda_{\alpha} \Big( \frac{V_w}{V_t} - \alpha \Big)^{2}
+ \frac{\lambda_{\mathrm{size}}}{k} \sum_{g}
\Big( \frac{n_g}{N/k} - 1 \Big)^{2} \\
+ \frac{\lambda_{\mathrm{fair}}}{kA} \sum_{g,a}
\big( \pi_{ga} - \bar{\pi}_a \big)^{2}.
\label{eq:loss}
\end{multline}
where $\alpha \in [0,1]$ denotes the prescribed diversity level and
$\lambda_{\alpha}$, $\lambda_{\mathrm{size}}$, and
$\lambda_{\mathrm{fair}}$ weigh the penalties. The diversity term, $\big(V_w/V_t - \alpha\big)^{2}$, penalises the
deviation of the within-group share from the prescribed level
$\alpha$, where
$\alpha = 1$ corresponds to groups as heterogeneous as the cohort.
This level is
prescribed rather than maximised, as the preferred degree of mixing
differs across departments. The
size term, $\big(\tfrac{n_g}{N/k} - 1\big)^{2}$, penalises the
deviation of the soft sizes from $N/k$, and
the fairness term, $\big(\pi_{ga} - \bar{\pi}_a\big)^{2}$, penalises
the deviation of every group composition
from the composition of the cohort, following the balance notion of Chierichetti
\textit{et al.}~\citeyearpar{chierichetti2017fair}.

Prescribing the within-group share of the variance simultaneously
determines the between-group separation, as the following proposition
establishes.
\propbox{prop:decomposition}{Diversity--comparability duality}{For
any soft assignment $\mathbf{P}$, the rows of which are probability
distributions over the groups, with $n_g > 0$ for every group and
$V_t > 0$, the following two properties hold:

\smallskip\noindent
(1) \textbf{Variance decomposition}: The total variance splits exactly
into a within-group and a between-group part as
\[
V_t = V_w + V_b,
\qquad
V_b = \frac{1}{N} \sum_{g} n_g
\big\lVert \boldsymbol{\mu}_g - \bar{\mathbf{z}} \big\rVert^2.
\]

\smallskip\noindent
(2) \textbf{Single-parameter control}: Prescribing the within-group
share determines the between-group share,
\[
\frac{V_w}{V_t} = \alpha
\;\Longleftrightarrow\;
\frac{V_b}{V_t} = 1 - \alpha.
\]}
\noindent The groups therefore become more comparable in the skill
space as $\alpha$ increases, and a single parameter determines both
within-group diversity and between-group comparability, two of the
three requirements of the problem. The proof is provided in
Appendix~B.

Since the embeddings depend on $\Theta$ and the
assignment probabilities on $\mathbf{E}$, the chain rule can be applied to factorise
the gradients of Equation~\ref{eq:loss} as
\begin{equation}
\frac{\partial L}{\partial \Theta} =
\frac{\partial L_{\mathrm{JE}}}{\partial \Theta} +
\sum_{n=1}^{N} \frac{\partial L_{\mathrm{grp}}}{\partial \mathbf{z}_n}
\frac{\partial \mathbf{z}_n}{\partial \Theta},
\quad
\frac{\partial L}{\partial \mathbf{E}} =
\frac{\partial L}{\partial \mathbf{P}}
\frac{\partial \mathbf{P}}{\partial \mathbf{E}},
\label{eq:chain}
\end{equation}
where $L_{\mathrm{grp}} = L - L_{\mathrm{JE}}$ collects the grouping penalties.
The objective, $L$ in Equation~\ref{eq:loss}, can therefore
be optimised jointly by backpropagation, and the
representation is shaped by the requirements of the
partition, with the detailed derivation provided in Appendix~C.

\subsubsection{Training, discretisation, and refinement.}
The optimisation problem $\min_{\Theta,\mathbf{E}} L$ is solved
with Adam~\citep{kingma2015adam} and yields a soft partition,
whereas the final allocation places each
student in exactly one group. The soft partition is therefore
discretised by a capacity-constrained greedy assignment. Each group
is given a capacity $c_g$ of either $\lfloor N/k \rfloor$ or
$\lceil N/k \rceil$ students, with the capacities summing to $N$,
such that any two groups differ in size by at most one student. Students
are
processed in decreasing order of their largest logit
$\max_g E_{ng}$, and student $n$ is assigned to
\begin{equation}
\hat{g}_n = \arg\max_{g \,:\, |G_g| < c_g} E_{ng},
\label{eq:greedy}
\end{equation}
which satisfies the size bounds by construction. The rounding of the
soft memberships may degrade the diversity target and
the fairness of the solution. Therefore, a size-preserving local search
is applied. Pairs of students from different groups
are swapped, and a swap is retained whenever it lowers the
criterion, defined as
\begin{equation}
J(G) = \Big( \frac{V_w(G)}{V_t} - \alpha \Big)^{2}
+ \Big( \frac{1}{kA} \sum_{g,a} \big| \pi_{ga}(G) - \bar{\pi}_a \big|
\Big)^{2},
\label{eq:polish}
\end{equation}
where $J(G)$ denotes the refinement criterion, $G$ the hard
partition,
$V_w(G)$ the within-group variance on $G$, and $\pi_{ga}(G)$ the
attribute proportions on $G$. The first term restores the
diversity target of Equation~\ref{eq:loss} and the second restores
the demographic balance of the groups. The complete training
procedure is summarised in Algorithm~\ref{alg:training} of
Appendix~E.
\rembox{rem:sizes}{Every partition returned by Equation~\ref{eq:greedy}
satisfies $|G_g| \in \{\lfloor N/k \rfloor, \lceil N/k \rceil\}$ for
all $g$, and every swap retained by the local search preserves this
property.}

\section{Experiments}

\subsubsection{Dataset description.}
The evaluation was performed on four real cohorts from the Department of Electrical
and Electronic Engineering at Imperial College London, of which two
are retrospective and two belong to the 2026/27 academic year. The retrospective EIE cohort comprises 83 students
with complete first-year marks across 16 assessment components,
allocated by the department into 24 tutorial groups of three to five
students, while the retrospective EEE cohort comprises 102 students
with the same 16 components, allocated into 26 groups of three to
four students. Gender and home/overseas status serve as the
sensitive attributes, and the manual allocations in operational use
during the academic year serve as the reference. The predecessor
system~\citep{jenkins2026fair} had not been applied to these cohorts, and the manual
allocation therefore constitutes the operational baseline. The
incoming EIE and EEE cohorts comprise 78 and 93 students
respectively, each described by 16 assessment components, and carry
no manual allocation to serve as a reference.

\subsubsection{Setup.}
All groupings were evaluated in a model-independent profile space, in
which the mean mark of each student is removed and each component is
standardised, such that no method is scored in its own
representation.
We report the within-group share of variance
$V_w/(V_w+V_b)$ as the \textit{diversity measure}, the mean absolute deviation
of the group-level attribute proportions from the cohort proportions
as the \textit{fairness measure}, the group size spread, and the $p$-value of
a one-way analysis of variance on mean marks across groups as \textit{a test for differences in mean
attainment across groups}. The learned methods were averaged over three
seeds, the diversity target was set to $\alpha=0.9$, and the two-stage
baselines pair a fixed or learned embedding with the same
size-constrained diversity search. The spectral baseline used the
Laplacian eigenmap of the predecessor system~\citep{jenkins2026fair}. The encoder consists of two
attention layers with a hidden width of $16$ and an embedding
dimension of $d=3$. Training runs for $400$ Adam steps at a
learning rate of $10^{-2}$, with loss weights
$\lambda_{\mathrm{inv}}=\lambda_{\mathrm{var}}=25$,
$\lambda_{\mathrm{cov}}=1$, $\lambda_{\alpha}=200$, and
$\lambda_{\mathrm{size}}=\lambda_{\mathrm{fair}}=50$. The views
were drawn with $\sigma_s=0.3$, $\sigma_a=1$, and
$\sigma_{\varepsilon}=0.2$ over $V=6$ pairs. The graph was
constructed with $c=0.5$ and $\delta=5$, where $\delta$ does not affect the
attention encoder. The local search evaluated $6000$ swaps.

\section{Results}
\begin{figure*}[!t]
\centering
\includegraphics[width=\textwidth]{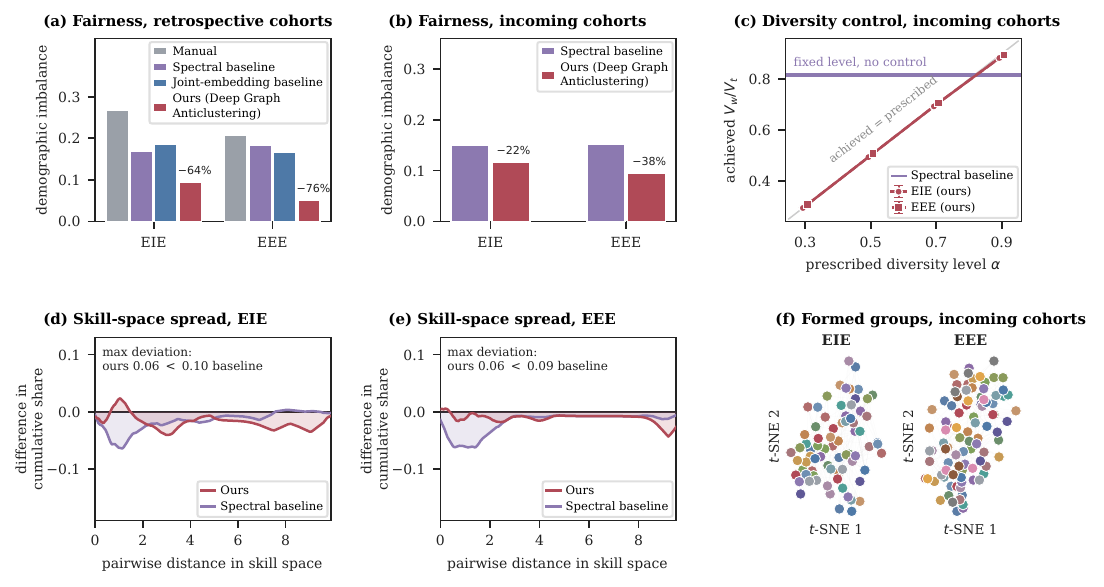}
\caption{Deep graph anticlustering on the retrospective and incoming cohorts of EIE and EEE.
(a), (b) Demographic imbalance on the retrospective and the
incoming cohorts, where the percentages mark the reduction achieved
by our method. (c) Achieved against prescribed diversity level on
the incoming cohorts; the grey diagonal marks the exact attainment
of the target, and the spectral baseline returns a single fixed
level. (d), (e) Deviation of the within-group distance distribution
from the between-group distribution, where our method remains
closer to zero. (f) The $t$-SNE embedding of each incoming cohort in the
profile space, with one colour per formed group.}
\label{fig:results}
\end{figure*}

Table~\ref{tab:main} and Figure~\ref{fig:results} summarise the
evaluation.

\begin{table}[!htb]
\centering
\scriptsize
\setlength{\tabcolsep}{2pt}
\newcommand{\pmsd}[1]{{\tiny$\pm$#1}}
\begin{tabular}{lccccc}
\toprule
& \shortstack{Manual\\allocation}
& \shortstack{Spectral\\baseline}
& \shortstack{Joint-\\embedding\\baseline}
& \shortstack{Ours\\(convolu-\\tional)}
& \shortstack{Ours\\(attention)} \\
\midrule
\multicolumn{6}{l}{EIE cohort ($N{=}83$, $k{=}24$)} \\
\cmidrule(lr){1-6}
Diversity $\uparrow$ & 0.725 & 0.816\pmsd{.012} & 0.759\pmsd{.020}
  & 0.757\pmsd{.021} & 0.739\pmsd{.010} \\
Imbalance $\downarrow$ & 0.267 & 0.170\pmsd{.023} & 0.185\pmsd{.012}
  & \cellcolor{cocopink}\textbf{0.095}\pmsd{.000}
  & \cellcolor{cocopink}\textbf{0.095}\pmsd{.000} \\
Size spread $\downarrow$ & 2 & 1 & 1 & 1 & 1 \\
$p$-value & 0.90 & 1.00 & 0.81 & 0.39 & 0.61 \\
\midrule
\multicolumn{6}{l}{EEE cohort ($N{=}102$, $k{=}26$)} \\
\cmidrule(lr){1-6}
Diversity $\uparrow$ & 0.717 & 0.840\pmsd{.002} & 0.817\pmsd{.008}
  & 0.788\pmsd{.005} & 0.788\pmsd{.003} \\
Imbalance $\downarrow$ & 0.207 & 0.183\pmsd{.026} & 0.166\pmsd{.015}
  & \cellcolor{cocolav}\underline{0.051}\pmsd{.001}
  & \cellcolor{cocopink}\textbf{0.050}\pmsd{.000} \\
Size spread $\downarrow$ & 1 & 1 & 1 & 1 & 1 \\
$p$-value & 0.69 & 0.97 & 0.99 & 0.95 & 0.92 \\
\bottomrule
\end{tabular}
\caption{Evaluation on the two retrospective cohorts in the common
profile space, as mean and standard deviation over three seeds; the
arrows indicate the preferred direction. The lowest demographic
imbalance is set in bold and highlighted in red, and the second
lowest is underlined and highlighted in purple,
whereas the diversity of our method is prescribed rather than
maximised.}
\label{tab:main}
\end{table}

\noindent\textbf{Comparison with the operational allocation.} The proposed
method improves on the manual allocation in diversity and demographic balance,
while matching or improving group-size balance and preserving the absence of statistically
detectable differences in overall group strength. As
Figure~\ref{fig:results}a shows, the
demographic imbalance falls from $0.267$ to $0.095$ on EIE and from
$0.207$ to $0.050$ on the EEE cohort, a reduction of $64\%$ and $76\%$
respectively. Table~\ref{tab:main} further reports that every
learned method balances the group sizes to within one student,
against a spread of two students in the manual EIE allocation. The
comparison of the diversity and the imbalance rows of
Table~\ref{tab:main} reveals that the two-stage baselines reach
higher raw diversity but reduce the imbalance far less than the
joint methods, which indicates that fairness does not follow from diversity
maximisation and must enter the objective. The $p$-values of the analysis of variance lie between
$0.39$ and $1.00$, far from significance for every method,
providing no evidence of statistically significant differences in mean
marks across groups.

\noindent\textbf{Encoder comparison.} The graph attention encoder performs
on par with its convolutional counterpart, and we retain it as the
default because its attention weights provide an inspectable diagnostic
of neighbour influence.

\noindent\textbf{Diversity control.} Across targets
$\alpha \in \{0.3, 0.5, 0.7, 0.9\}$, the achieved within-group
share of variance in the learned skill space, measured on the final
groups, deviates from the target by at most $3 \times 10^{-6}$, with a standard deviation
below $10^{-5}$ across seeds. The diversity
of the groups is therefore a parameter that a department sets rather
than an outcome it hopes for. The same control holds on the
incoming cohorts of the 2026/27 academic year, as
Figure~\ref{fig:results}c illustrates. Targets beyond $0.9$ do not raise the
achieved level. At $\alpha \in \{0.95, 1\}$, the achieved share
saturates between $0.87$ and $0.90$ in these experiments, with a
standard deviation of up to $0.05$. The allocation therefore uses $\alpha = 0.9$, the highest tested
level attained within the reported numerical tolerance.

\noindent\textbf{Incoming cohorts.} As shown in
Figure~\ref{fig:results}b, the provisional
allocation, produced for the deployment described below, reduces the demographic imbalance of the spectral stage it replaces
by $22\%$ and $38\%$. Furthermore,
Figures~\ref{fig:results}d and~\ref{fig:results}e show that
the distribution of the pairwise distances within the formed groups
deviates from the distribution across groups by at most $0.06$ in
cumulative share, against $0.10$ and $0.09$ for the spectral
stage, indicating a closer match between the within-group and the
between-group distance distributions.

\noindent\textbf{Sensitivity.} Varying the embedding dimension over
$d \in \{2, 3, 4\}$, the hidden width over $\{8, 16, 32\}$, and the
fairness weight over $\lambda_{\mathrm{fair}} \in \{25, 50, 100\}$
on the incoming cohorts, one factor at a time, leaves the
demographic imbalance unchanged to three decimal places and moves
the diversity share by less than $0.02$.
The values reported in the Setup are therefore development defaults
rather than tuned settings. Appendix~F presents
the analysis in graphical form.

\section{Deployment}
\textbf{Integration.} The predecessor system~\citep{jenkins2026fair} was previously deployed in the
Department of Electrical and Electronic Engineering at Imperial
College London, and the
proposed framework enters the same pipeline as a replacement for the
embedding-and-search stage. Both systems employ the same inputs, the
assessment marks and the sensitive attributes held by the department,
and both use the same group-size requirements and fairness
criteria. The data handling, the constraint definitions, and the
downstream tooling therefore remain unchanged.

\noindent\textbf{Deployment path.} The tutorial-group
allocations of the EEE and EIE cohorts for the 2026/27
academic year were produced with the proposed framework in September
2026 and adopted by the Education Office. The allocations satisfy the
operational requirements supplied by the office, which Appendix~G
details together with the deployment plan in Table~\ref{tab:deploy}. Relative to the spectral stage it replaces, the
gender-balanced provisional allocation reduces the demographic
imbalance on both cohorts, as shown in Figure~\ref{fig:results}b. The
diversity level is presented to the Education Office as a
single parameter, leaving the pedagogical choice to the
department rather than having it imposed by the model.

\noindent\textbf{Risks and safeguards.} The principal risks of the
deployment stem from the use of sensitive attributes. The attributes enter the objective only through
group-level proportions, and the fairness measure reported above is
monitored for every allocation. The notion of similarity
deliberately excludes the absolute level of
attainment, and the groups accordingly mix profiles of
complementary strengths
rather than rank students by overall marks. Training on a cohort of this size
completes in under half a minute on a standard processor, and the
variance across seeds
in Table~\ref{tab:main} characterises the run-to-run variability
that the staff may expect. The attention weights provide an
interpretable diagnostic of which neighbouring students contributed most
strongly to the learned representation, supporting the review by the
teaching staff. The spectral stage remains available as a fallback throughout the
transition,
and the department can revert to it at any time.

\section{Conclusion and Future Work}
We have introduced \emph{deep graph anticlustering}, a joint
learning paradigm
of a skill representation and a diverse, fair student
partitioning. On two real cohorts, the learned groups were more
skill-diverse than the manual allocations, reduced
demographic imbalance by $64\%$ and $76\%$, respectively, and met the prescribed
diversity level on the final groups in the learned skill space.

Future work proceeds in three directions. The correlation graph of
Equation~\ref{eq:graph} is the only component of the framework that
is not learned from data, and learning the graph structure jointly
with the representation and the partition would remove this
limitation. Furthermore, the effect of the formed groups on learning
outcomes and student experience will be assessed at the end of the 2026/27 academic year. Finally, the
pipeline employs the assessment marks and sensitive attributes
(such as gender, disability, and home/overseas status) that every department holds, and we intend to extend the deployment to other departments
across the university.

\clearpage
\section*{Ethical Statement}
The sensitive attributes used by the framework are held by the
department under its data-protection procedures and are not released.
They enter the objective only through group-level proportions, and the
available attributes differ across cohorts. The fairness and diversity
measures describe group composition and serve as proxies, since
learning outcomes and student experience have not yet been evaluated.
The evaluation covers two retrospective and two incoming cohorts from a
single department, with the learned methods assessed over three seeds,
and broader validation across departments is left to future work.

\bibliography{references}

\appendix
\begin{figure*}[t]
\centering
\includegraphics[width=0.70\textwidth]{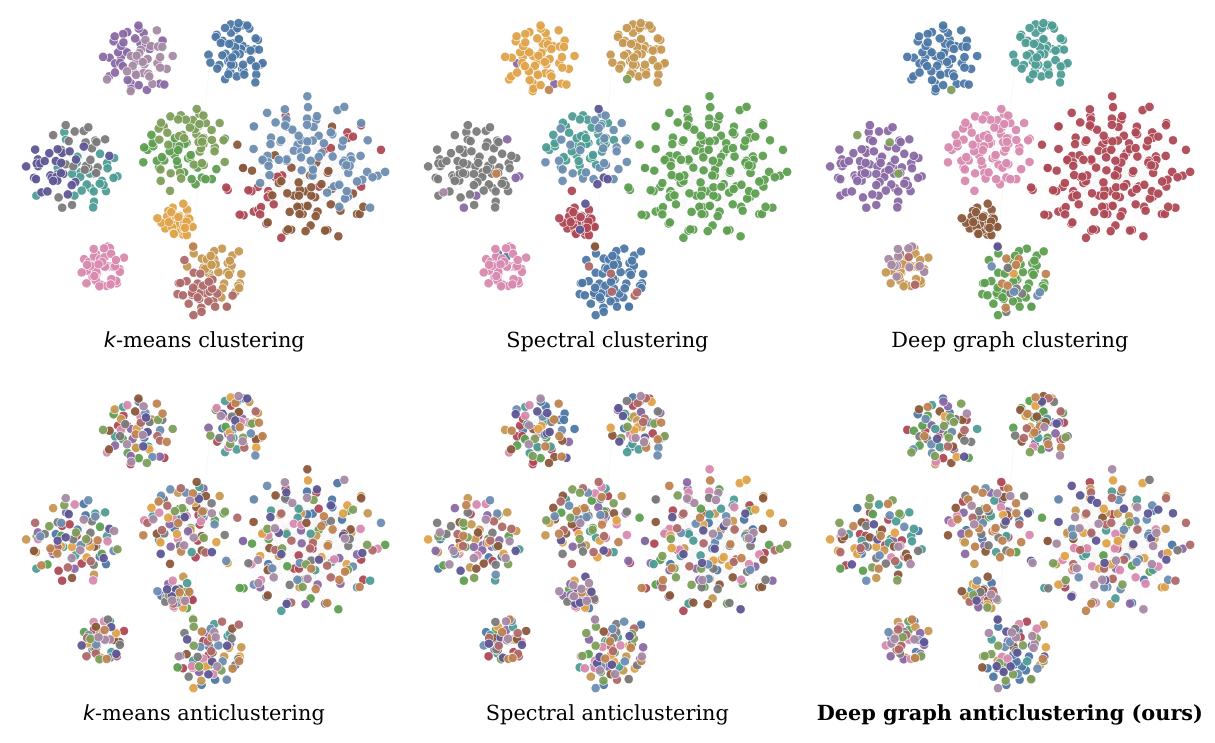}
\caption{Illustration of the objective reversal on a $t$-SNE
embedding of a synthetic population, with one colour per group. The
top row shows three clustering variants, which gather similar points
into the same group. The bottom row shows the corresponding
anticlustering variants, which spread every group across the whole
population under balanced group sizes. The deep graph panels are
produced with the presented framework.}
\label{fig:toy}
\end{figure*}
\begin{figure*}[!t]
\centering
\includegraphics[width=0.66\textwidth]{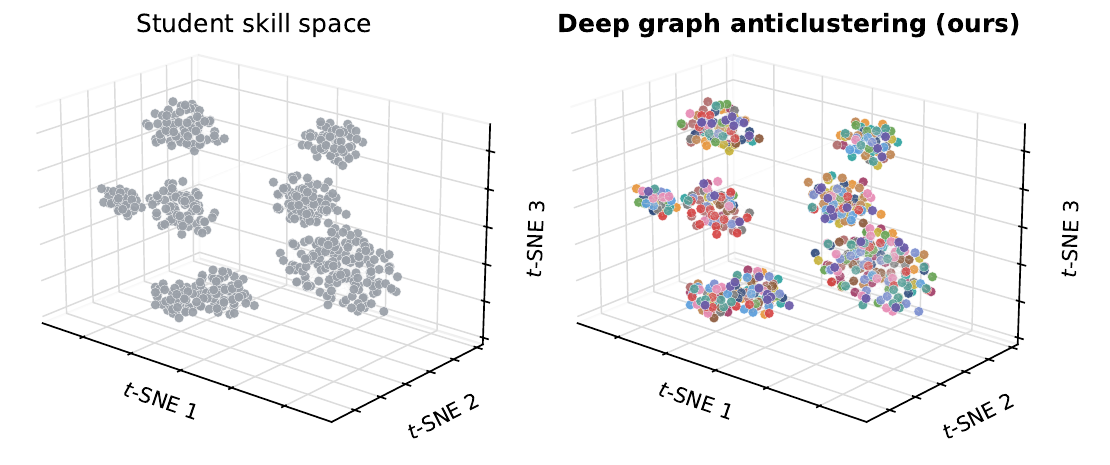}
\caption{The synthetic population in a three-dimensional $t$-SNE
embedding. The left panel shows the student skill space, and the right panel shows the partition
produced by deep graph anticlustering, with one colour per group,
where every group spans the whole population.}
\label{fig:toy3d}
\end{figure*}
\begin{figure*}[t]
\begin{minipage}[t]{0.47\textwidth}
\vspace{0pt}
\begin{algorithm}[H]
\small
\caption{Deep graph anticlustering}
\label{alg:training}
\begin{algorithmic}[1]
\STATE \textbf{Input:} Mark profiles $\{\mathbf{x}_n\}_{n=1}^{N}$,
sensitive attributes, group count $k$, diversity level $\alpha$
\STATE \textbf{Output:} Student partition $\{\hat{g}_n\}_{n=1}^{N}$
\STATE Build the correlation graph of Equation~\ref{eq:graph}
\STATE Initialise the encoder parameters $\Theta$ and the logits $\mathbf{E}$
\WHILE{not converged}
\STATE Draw $V$ pairs of perturbed views by Equation~\ref{eq:views}
\STATE Encode the perturbed views and the unperturbed marks on the
student graph by Equations~\ref{eq:att} and~\ref{eq:encoder}
\STATE Form the soft assignment $\mathbf{P}$ by the row-wise softmax
of $\mathbf{E}$
\STATE Evaluate the loss $L$ of Equation~\ref{eq:loss} from the
embeddings and $\mathbf{P}$
\STATE Update $\Theta$ and $\mathbf{E}$ by Adam with the gradients of
Equation~\ref{eq:chain}
\ENDWHILE
\STATE Obtain the final embeddings by a pass over the unperturbed marks
\STATE Discretise $\mathbf{P}$ by the capacity-constrained assignment
of Equation~\ref{eq:greedy}
\STATE Refine the partition by the size-preserving swap search of
Equation~\ref{eq:polish}
\end{algorithmic}
\end{algorithm}
\end{minipage}\hfill
\begin{minipage}[t]{0.47\textwidth}
\vspace{0pt}
\centering
\includegraphics[width=0.62\textwidth]{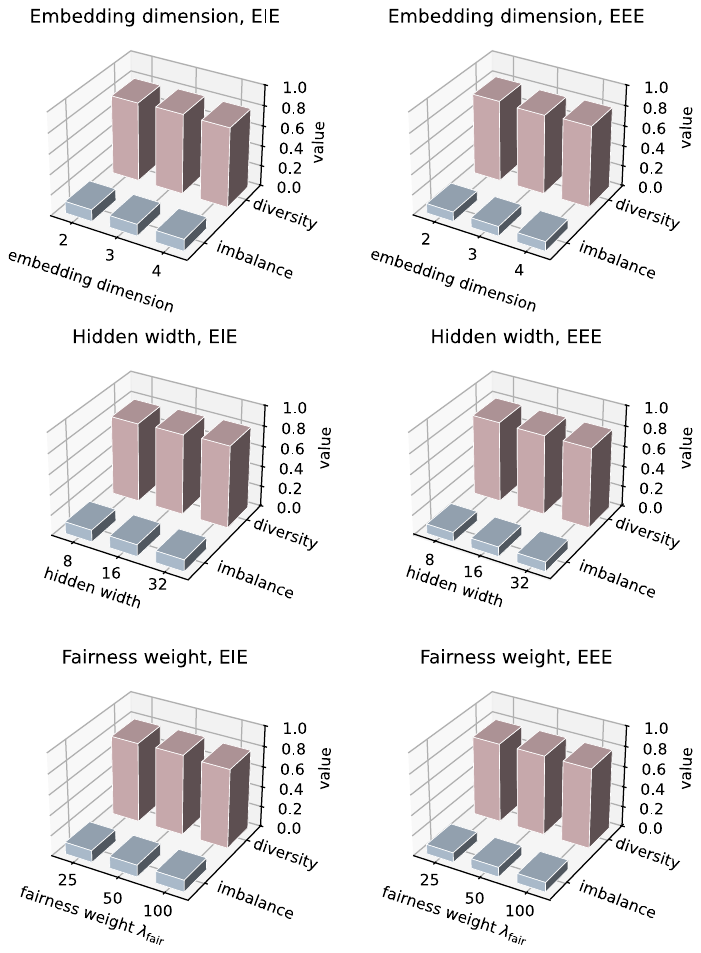}
\caption{The demographic imbalance and the within-group diversity
share of the incoming cohorts under varied embedding dimension,
hidden width, and fairness weight $\lambda_{\mathrm{fair}}$. The
demographic imbalance is unchanged to three decimal places, while the
diversity share varies by less than $0.02$.}
\label{fig:sens3d}
\end{minipage}
\end{figure*}
\begin{table*}[!b]
\centering
\small
\begin{tabular}{@{}lllp{7.6cm}@{}}
\toprule
Stage & Status & Timeline & Description and checks \\
\midrule
Retrospective validation & \donecell & August 2026 &
The framework was evaluated against the manual allocations of the
two retrospective cohorts, with the results reported in
Table~\ref{tab:main} and Figure~\ref{fig:results}. \\
Provisional allocation & \donecell & September 2026 &
The tutorial groups of the two incoming cohorts were produced with
the framework and handed to the Education Office in the standard
roster format. \\
Extended operational constraints & \donecell & September 2026 &
The Education Office supplied the operational requirements of the
department, and the provisional allocation satisfies them: no group
contains exactly one woman, no group contains exactly one student
from a widening-participation background, at most two students of
the same nationality are placed in a group, and the home and
overseas shares of every group remain close to the cohort shares. \\
Review by the Education Office & \donecell & September 2026 &
The office reviewed the provisional allocation before the release. \\
Release & \donecell & October 2026 &
The reviewed groups were released to the students at the start of the
academic year, while the spectral stage remains available as a fallback
throughout the transition. \\
Monitoring & \plancell & 2026/27 academic year &
The fairness measure is computed for every released allocation, the
feedback of the teaching staff is collected during the year, and the
effect of the formed groups on learning outcomes is assessed at the
end of the 2026/27 academic year. \\
Extension & \plancell & from 2027 &
The adoption of the pipeline is planned for the further allocation
tasks of the department, such as project teams and laboratory pairs,
and first for the Faculty of Engineering and then for the departments
across the university, which hold the same
marks and attributes. \\
\bottomrule
\end{tabular}
\caption{The deployment plan of deep graph anticlustering, with the status and
the checks of every stage.}
\label{tab:deploy}
\end{table*}
\section{Appendix A. Proof of Proposition~\ref{prop:invariance}}

Let $\tilde{\mathbf{x}}_n = s\,\mathbf{x}_n + a\mathbf{1}$ with
$s > 0$ denote a perturbed profile of
Equation~\ref{eq:views} without the noise term. The correlation coefficient
centres its arguments, and the centring removes the additive shift,
since $\tilde{\mathbf{x}}_n - \bar{\tilde{x}}_n \mathbf{1} =
s (\mathbf{x}_n - \bar{x}_n \mathbf{1})$, where $\bar{x}_n$ denotes
the mean of the entries of $\mathbf{x}_n$. The factor $s$ multiplies
both the covariance in the numerator of the correlation coefficient
and the standard deviation of $\tilde{\mathbf{x}}_n$ in its
denominator, and therefore cancels in the ratio. We thus obtain
$\mathrm{Corr}(\tilde{\mathbf{x}}_n, \mathbf{x}_m) =
\mathrm{Corr}(\mathbf{x}_n, \mathbf{x}_m)$, and the threshold and
the weights in Equation~\ref{eq:graph} remain unchanged.
\hfill $\square$

\section{Appendix B. Proof of Proposition~\ref{prop:decomposition}}

Since the rows of $\mathbf{P}$ sum to one, the total variance
admits the expansion
$N V_t = \sum_{n} \lVert \mathbf{z}_n - \bar{\mathbf{z}} \rVert^2
= \sum_{n,g} P_{ng} \lVert \mathbf{z}_n - \bar{\mathbf{z}} \rVert^2$.
The decomposition $\mathbf{z}_n - \bar{\mathbf{z}} = (\mathbf{z}_n -
\boldsymbol{\mu}_g) + (\boldsymbol{\mu}_g - \bar{\mathbf{z}})$ is next
substituted into this expression, and upon expanding the square, we
obtain
\begin{multline*}
N V_t = \sum_{n,g} P_{ng} \lVert \mathbf{z}_n - \boldsymbol{\mu}_g
\rVert^2 + \sum_{g} n_g \lVert \boldsymbol{\mu}_g - \bar{\mathbf{z}}
\rVert^2 \\
+ 2 \sum_{g} (\boldsymbol{\mu}_g - \bar{\mathbf{z}})^{\top}
\sum_{n} P_{ng} (\mathbf{z}_n - \boldsymbol{\mu}_g).
\end{multline*}
The inner sum of the last term vanishes, as
$\sum_{n} P_{ng} \mathbf{z}_n = n_g \boldsymbol{\mu}_g$ holds by
Equation~\ref{eq:soft-stats}. Dividing by $N$ yields
$V_t = V_w + V_b$, and the constraint $V_w / V_t = \alpha$ is
therefore equivalent to $V_b / V_t = 1 - \alpha$.
\hfill $\square$

\section{Appendix C. Gradients of the Objective}

The factors of Equation~\ref{eq:chain} are derived below. The
elements of the Jacobian of the row-wise softmax are given by
\[
\frac{\partial P_{ng}}{\partial E_{nh}} =
P_{ng}\big(\delta_{gh} - P_{nh}\big),
\]
where $\delta_{gh}$ denotes the Kronecker delta. Hence, any term
$\phi$ of the objective satisfies
\[
\frac{\partial \phi}{\partial E_{nh}} =
\sum_{g=1}^{k} \frac{\partial \phi}{\partial P_{ng}}\,
P_{ng}\big(\delta_{gh} - P_{nh}\big).
\]
On the encoder side, the derivative of the within-group
variance with respect to an embedding is
\[
\frac{\partial V_w}{\partial \mathbf{z}_m} =
\frac{2}{N} \sum_{g} P_{mg}\big(\mathbf{z}_m - \boldsymbol{\mu}_g\big),
\]
where the dependence through the centroids vanishes by the
identity $\sum_{n} P_{ng} (\mathbf{z}_n - \boldsymbol{\mu}_g) =
\mathbf{0}$, established in Appendix~B. The remaining factor,
$\partial \mathbf{z}_m / \partial \Theta$, corresponds to the
standard backpropagation through the attention layers of
Equations~\ref{eq:att} and~\ref{eq:encoder}. The encoder gradient further includes the term
$\partial L_{\mathrm{JE}}/\partial \Theta$, computed through the
embeddings of the perturbed views.

\section{Appendix D. Illustration of the Objective Reversal}
Figure~\ref{fig:toy} illustrates the reversal of the clustering
objective on a synthetic population, shown through a $t$-SNE
embedding. Clustering gathers similar points into the same group,
whereas anticlustering spreads every group across the whole
population under balanced group sizes, and the behaviour repeats
across the $k$-means, the spectral, and the deep graph families.
Figure~\ref{fig:toy3d} presents the same population in a
three-dimensional $t$-SNE embedding, with the student skill space and the
partition produced by the presented framework.

\section{Appendix E. Training Procedure}
The complete procedure of the framework is summarised in
Algorithm~\ref{alg:training}.

\section{Appendix F. Sensitivity Visualisation}
Figure~\ref{fig:sens3d} illustrates the sensitivity of the framework
to its hyperparameters. The tested ranges cover the
embedding dimension, $d \in \{2, 3, 4\}$, the hidden width,
$\{8, 16, 32\}$, and the fairness weight,
$\lambda_{\mathrm{fair}} \in \{25, 50, 100\}$. Across these
ranges, the demographic imbalance of the incoming cohorts is unchanged
to three decimal places, while the within-group diversity share varies
by less than $0.02$.

\section{Appendix G. Deployment Plan}
Table~\ref{tab:deploy} lists the stages of the deployment, the
status of every stage, and the checks attached to it. The completed
stages are marked with a tick, and the remaining stages are tracked
with the Education Office of the department.

\end{document}